# Russian and Brazilian draughts are solved

Victor Naumik[1]*, Vasily Naumik[2]

[1] Independent researcher, Gdańsk, Poland. [2] Independent researcher, Gdynia, Poland.

*Corresponding author. Email: vicnaum@gmail.com

**Abstract:** We prove that both Russian and Brazilian draughts, two relatives of checkers, are draws: From the starting position, neither player can force a win. For each game, a computer search linked the starting position to tables of solved endgames with more than 600 billion positions. We generated certificates with over a billion small claims, each checkable by looking one move ahead. Several verifying programs checked all certificates and endgame tables. One of them, written in Lean, has a formally verified proof that it can accept only if the game is a draw. Anyone can repeat these checks without repeating the search.

## Introduction

We solve two relatives of checkers, Russian and Brazilian draughts. Both games are draws: From the starting position, neither side can force a win, and each side has a strategy that never loses. In the usual terms, the games are weakly solved (*1*): We know the result from the starting position and how to achieve it, but not the result of every other position. We found no earlier proof of how either game ends.

What matters beyond solving the games themselves is how our result can be checked. A sudoku can be hard to solve, but a finished one is easy to check, no matter who filled it in. Solutions of large games are often not like this. Ours can be checked without repeating the whole search.

For every result that our proof needs, the search wrote down its reason as a small claim. We verified all claims with several verifying programs, each in less than an hour, and tested the tables of solved endgames (endgame tables) beneath them. We then verified everything once more in Lean (*2*), a language for programs and mathematical proofs: A formally verified proof shows that this check can succeed only if the game is a draw. It took about a day for each game.

## Previous work

A game is called “solved” when we know how it ends if both sides play as well as possible, and can show why (*1*). Nine men’s morris, awari, and a form of poker have been solved (*3–5*), and a solution of Othello has been reported in a preprint (*6*). The best-known case is checkers. In 2007, after computations that had begun in 1989, Schaeffer and colleagues showed that it is a draw when neither side makes a mistake (*7*). Shortly before we completed this work, Italian draughts, in which men capture only forward and kings move one square, was announced as solved, with a proof that can be checked (*8*).

The evidence comes from programs that can run for years and leave behind more data than anyone can read, so results like these are hard to check. For checkers, only the opening part of the proof was kept; recomputing the rest required the program that had found it. Others confirmed important parts of the tables of solved endgames, but the search program “has not been independently verified,” its authors wrote in the supplement to (*7*). A doubter can do little except repeat the whole computation.

## The two games

Both Russian and Brazilian draughts use the 32 dark squares and the 24 pieces of checkers and have as many possible positions, about 500 billion billion ($5.0 \times 10^{20}$). Unlike in checkers, men capture backward as well as forward, and kings move and capture along whole diagonals. The two games differ from each other in two rules: which captures a player may choose, and when a man becomes a king (*9*, *10*). The supplementary materials give the rules in full. We describe the method and its checks for Russian draughts first.

## Our method

### Computing endgame tables and searching for a proof

Like the checkers proof, ours works from both ends of the game and meets in the middle (Fig. 1). Working backward from finished games, a computer can find the result of every position with few pieces (*11*, *12*). We computed endgame tables that give the result (win, draw, or loss) of every position with 2 to 8 pieces and at most six on a side. Of the positions with 9 pieces, with the same limit, the proof uses only the 6% that have at most two kings on the board. For these, the endgame tables do not always give the exact result, but they give bounds on it, such as “White cannot win.” Such bounds, like the partial endgame tables used in checkers (*13*), often suffice because the proof asks two separate questions: whether White can force a win, and whether Black can. Whatever is missing from the endgame tables can cost extra search but cannot make the proof wrong. All endgame tables together cover 613 billion positions.

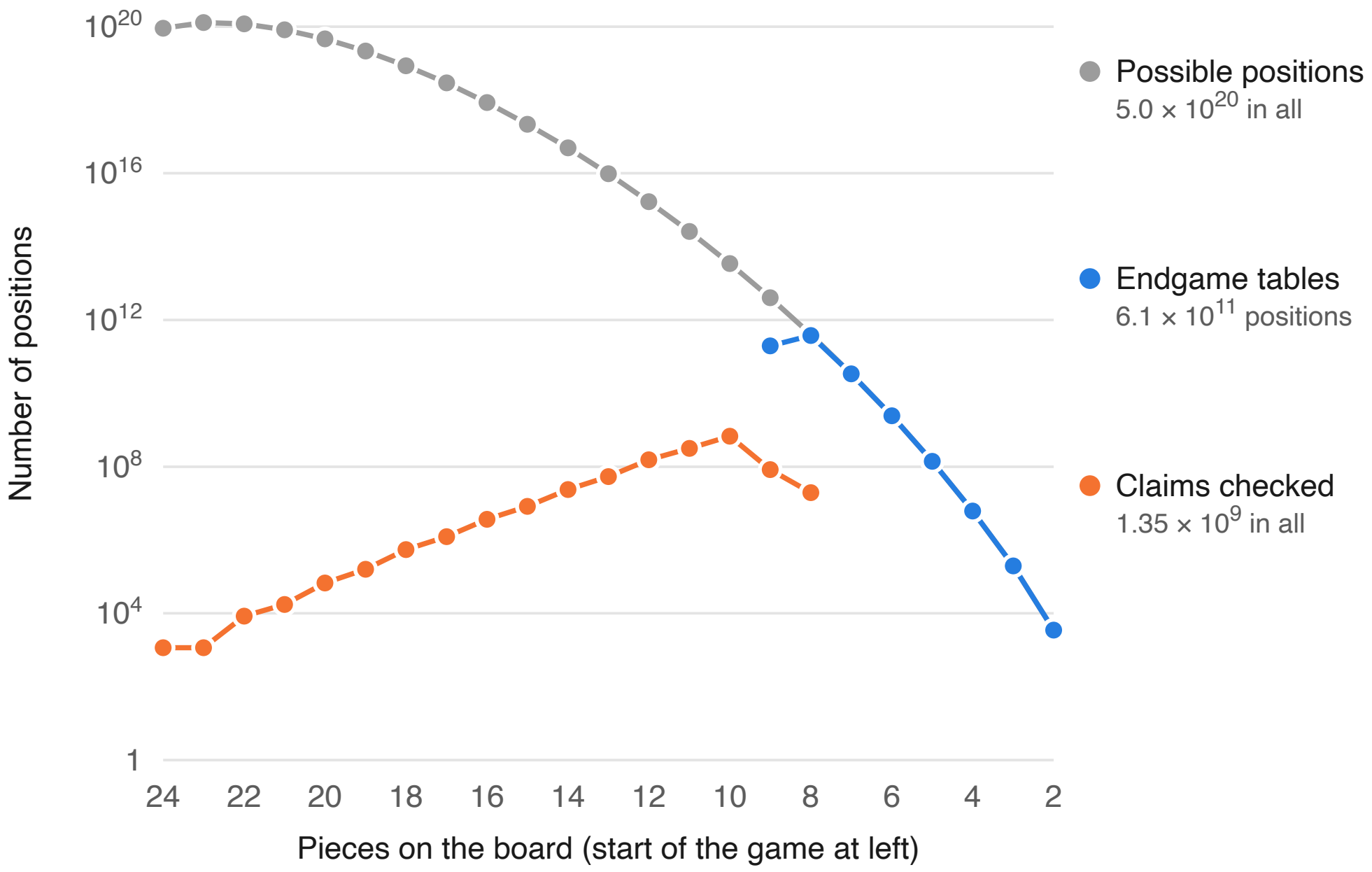

**Fig. 1. Where the search meets the endgame tables for Russian draughts.** With 20 pieces, for example, 67,482 claims are enough, although $4.6 \times 10^{19}$ positions are possible.

From the front, a search program works its way down to the endgame tables. It always turns to the position whose result looks cheapest to settle, a method called proof-number search (*14–16*). A small neural network, trained on earlier searches, guesses how much work each new position will take; similar guidance has been used in shogi and Hex (*17*, *18*). A bad guess costs time but cannot make the result wrong.

## Checking the proof one move at a time

To prove that White cannot force a win, every legal move by White must be examined. For each of them, however, a single reply by Black is enough, provided that White still cannot force a win after it (Fig. 2). Black’s other replies need not be examined. The same holds at White’s next move, and so on, until a line reaches a position whose result is known from the endgame tables or one that was already examined. The proof that Black cannot force a win works in the same way with the colors exchanged. For short, we write “cannot win” for “cannot force a win.”

The search records these steps as claims. The proof needs two kinds: The player to move cannot win, or the player to move at least draws. The claims needed for the result form a certificate. Each of them can be checked by looking one move ahead. “White cannot win” requires that Black at least draws after every move by White; “Black at least draws” requires one move after which White cannot win. Every position reached in this way must have a claim of its own or be settled by the endgame tables. A line may return to an earlier position; if play repeats forever, the game is a draw.

After White opens c3-b4 and Black answers f6-g5, for example, White has eight moves, and the certificate covers all of them. One of them, b4-c5, forces Black to capture. The certificate contains one reply, the capture from d6 to b4, and covers every subsequent move by White.

This rule, every move for one side but only one move for the other, also keeps the proof small. If every turn offered ten moves, six turns would give a million lines of play, but the proof would have to follow only a thousand. Many of these lead to the same positions, and each line stops when it reaches an endgame table or an earlier position. So 1.35 billion claims settle a game with 500 billion billion positions.

If every claim follows in this way from other claims and from endgame tables that are right, then all of them are true (proven in the supplementary text and verified with Lean). Such certificates are standard in computer science (*19*, *20*), and large mathematical proofs are now checked with them (*21*). The variant losing chess was solved as a win, also with proof files and a checking program (*22*).

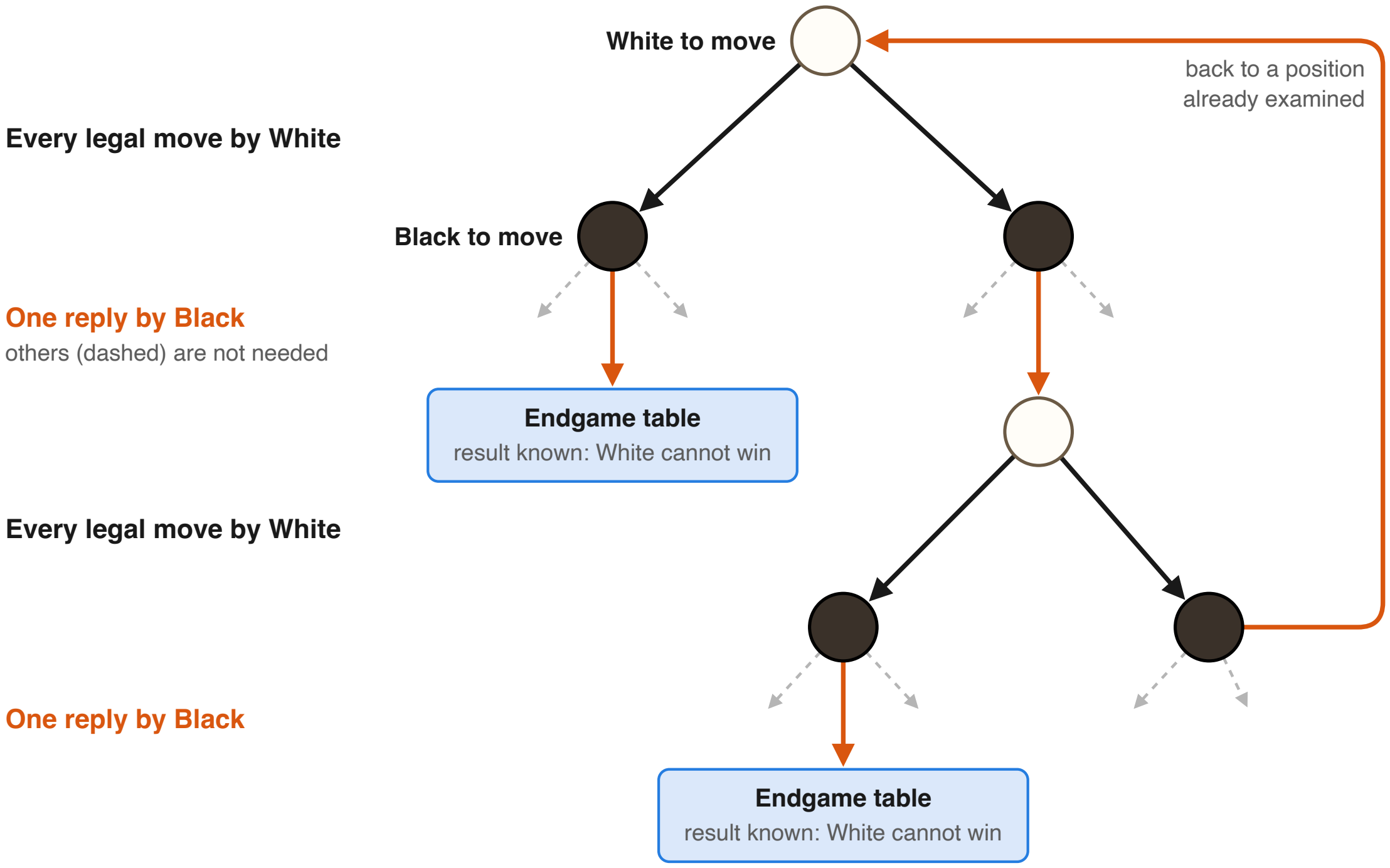

**Fig. 2. Every move by White, one reply by Black.** Part of a proof that White cannot win. For simplicity, White has only two moves at each turn here. A line ends when the endgame tables give the result or when it returns to a position that was already examined.

Repeated positions are a known source of error in game searches (*23*, *24*). An error in our search, of this or any other kind, could not lead to a wrong result, because every claim is checked afterward. If a claim were wrong, the check would fail.

## Proving the starting position in three statements

A draw requires two proofs: Black cannot win, and White cannot win. For the first, one good opening move by White is enough. For the second, Black needs a good reply to each of White’s seven possible opening moves. We divided this into three statements, each with its own certificate (Fig. 3 and Table 1). Moves are numbered in pairs; dots replace White’s move, as in 1...f6-g5.

*Statement 1.* After 1.c3-b4, Black cannot win.

*Statement 2.* After 1.c3-b4 f6-g5, White cannot win.

*Statement 3.* After each of White’s six other first moves, White cannot win.

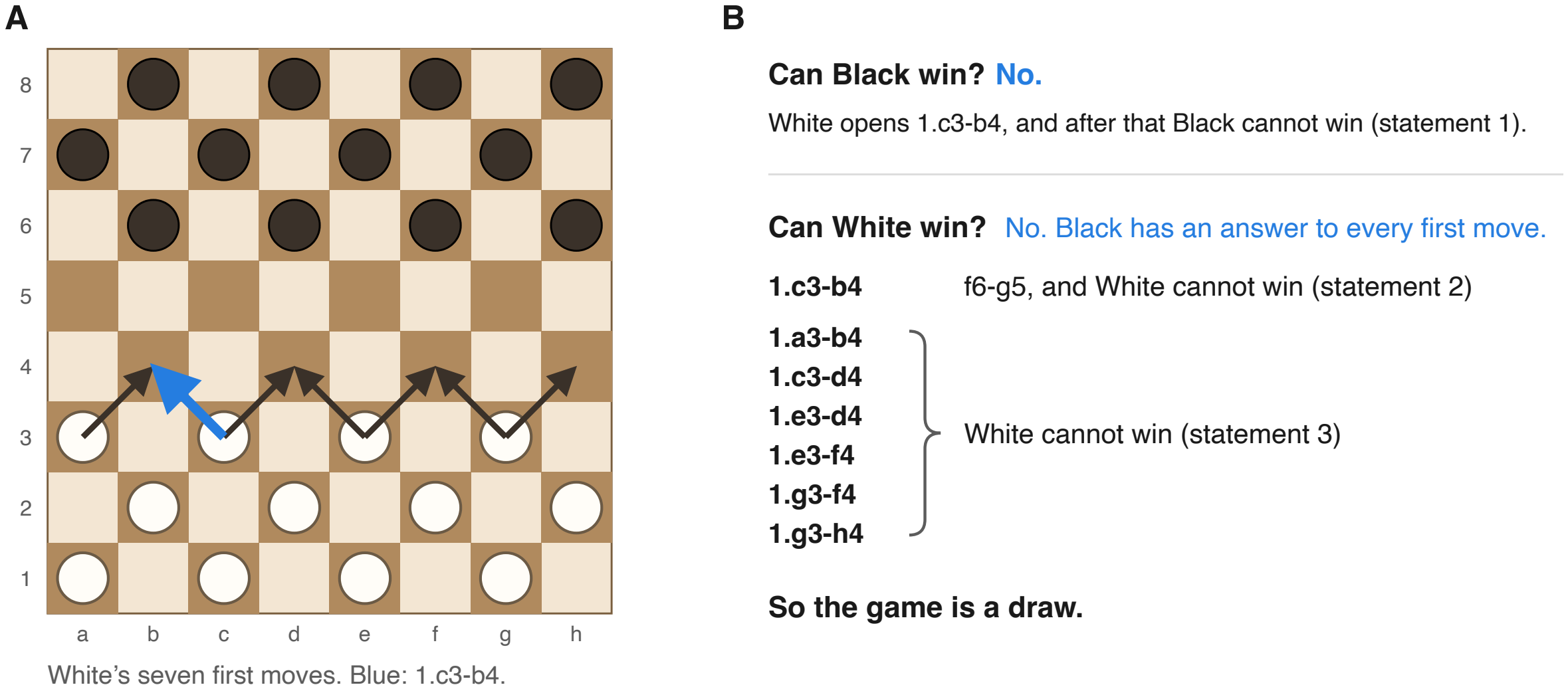

**Fig. 3. White’s seven first moves.** (**A**) The starting position. (**B**) How the three statements prove the draw. They are the same for both games.

Statement 1 shows that Black cannot win, because White can open with 1.c3-b4. Statements 2 and 3 together cover all seven opening moves and show that White cannot win. The starting position is therefore a draw.

**Table 1. The three statements and their proofs for both games.** No claim was refused, either by the verifying programs or in Lean. Sums were rounded separately. Certificate 2 for Russian draughts also contains some claims that the result does not need; two of the verifying programs skipped these (Table 2).

| | Statement 1 | Statement 2 | Statement 3 | Sum |
| --- | ---: | ---: | ---: | ---: |
| First moves | 1.c3-b4 | 1.c3-b4 f6-g5 | six others | |
| Proven | Black cannot win | White cannot win | White cannot win | |
| Russian: positions searched (billions) | 51.0 | 16.4 | 96.5 | 163.9 |
| Russian: search time (hours) | 4.3 | 1.4 | 8.6 | 14.3 |
| Russian: claims in the certificate (millions) | 480 | 224 | 641 | 1346 |
| Brazilian: positions searched (billions) | 57.9 | 37.9 | 117.6 | 213.4 |
| Brazilian: claims in the certificate (millions) | 406 | 150 | 586 | 1142 |

The final search examined 164 billion positions in 14.3 hours on one laptop. The authors of the checkers proof give $10^{14}$ positions as a ballpark estimate of their search (*7*), roughly 600 times as many. Much of this may lie in the games themselves: By van Horssen’s lower bounds, checkers has about 240,000 times as many lines of play as Brazilian draughts (*25*), and an ideal search grows roughly with the square root of that number, here a factor of about 490. Our tools helped, too: Without the neural network, the search for statement 2 needed about three times as many positions.

## Verifying the result

We verified the claims with three verifying programs. Each starts from the positions to be proven, follows the claims on which they rest, and generates all moves itself. All three accepted the certificates without a single failure (Table 2). Two of them share no code with the search, and one was written from the supplementary text alone.

The endgame tables themselves were tested, so the proof does not rest on the program that computed them. They store a result only where the player to move has nothing to capture, 141 billion positions in all; elsewhere the captures are played out first. For each stored “cannot win” or “at least draws,” we made every move and confirmed that the results one move later agree. There was no failure. All such entries are therefore true, no matter how they were computed (also proven in the supplementary text). Tests of this kind are old (*26*).

We then verified everything once more in Lean. The rules of the game and a further verifying program were written in Lean, together with a proof, verified by Lean, that this program can accept only if the starting position is a draw under these rules. It accepted all endgame tables and all claims in a single run of 18 hours. We compared the formal rules with the official texts and with seven draughts programs written by others (Table 2). One of us (Vasily N.), a Master of Sport in draughts, also read an explanation of the formal rules with examples and found no error.

Our endgame tables also agree with those of two draughts programs by others, Aurora (*27*) and Taiga (*28*), wherever we could compare them (Table 2).

One must still trust that the rules were stated correctly, that either Lean and its compiler or one of our separately written verifying programs and the test of the endgame tables work correctly, and that the computers and their standard software worked. No person has yet read these programs line by line. Everything reported here comes from a single project. Nobody outside it has yet repeated the check, but we have published what is needed to do so (*29*, *30*).

**Table 2. What was checked for Russian draughts, and against what.** “Separate” means written by us without code from the part being checked; “outside” means made by others. Materials and methods describe the verifying programs (“verifiers”) and further checks.

| Part of the proof | Checked by | Extent | Failures or differences |
| --- | --- | --- | --- |
| Claims in the certificates | Verifying program 1 | 1,345,933,876 claims | 0 |
| Claims in the certificates | Verifying program 2 (separate) | 1,327,789,961 claims | 0 |
| Claims in the certificates | Verifying program 3 (separate) | 1,327,789,961 claims | 0 |
| All 398 compact endgame tables | Faster version of verifying program 2 (shares code with it) | 141,392,493,442 entries, of which 9,849,263,772 are “unknown” and claim nothing | 0 |
| Endgame tables with 8 pieces | Aurora (outside) | 27,544,551,961 values | 0 |
| Endgame tables with 2 to 7 pieces | Taiga (outside) | Wins and losses in 259 classes | 0 |
| Rules of movement (search) | Published move counts (outside) | 545,059,387 sequences of 12 moves, six by each side | 0 |
| All 398 compact endgame table files, and all claims in the certificates | Verifying program in Lean, whose acceptance is proven to imply the result (separate) | 612,900,815,841 positions and 1,345,933,876 claims | 0 |
| Rules of movement (formal rules in Lean) | Seven programs for draughts (outside) | 349,859 positions | 0 |

## Applying the method to Brazilian draughts

To test the method on a second game, we changed the two rules, computed new endgame tables, and repeated the search and its checks for Brazilian draughts. Nothing from the Russian proof served as evidence, but it told us where to look: We pointed the search to most of the replies that had worked for Black, and all seven work here, too. A single gaming graphics card computed all endgame tables with up to 8 pieces and the part with 9 pieces that the proof uses, 638 billion positions in all, in less than two hours. Graphics cards have rarely been used for this (*31*). The search examined 213 billion positions.

We verified all 1.14 billion new claims in the certificates with two verifying programs (Table 1) and tested all endgame tables, without a failure. These programs share some code, so the checks are less independent than those for Russian draughts. The verifying program in Lean, with its proof adapted to the Brazilian rules, also accepted all endgame tables and all claims, in a single run of 25 hours.

## Playing with the proof

A certificate is also a strategy. Whenever the protected side is to move, at least one move leads to a position in which the opponent cannot win. The certificates and the tested endgame tables together thus contain a complete strategy for each side. For Russian draughts, we built a program that follows it.

Starting from the initial position, it never loses: It has a safe answer to every legal move of the opponent (materials and methods). It may still miss a win, because the proof only says how to stay safe, not how to punish a mistake.

The proof methods can also be used to test classic draughts theory. For example, a standard manual of Russian draughts from 1985 (*32*) says that the second move can already lose: White loses after 1.g3-h4 b6-a5 2.e3-d4 and Black after 1.a3-b4 b6-a5 2.e3-d4 d6-e5. Our searches support both verdicts: Black wins with 2...c7-b6 and White with 3.f2-e3. The opening 1.c3-d4 f6-e5 2.d4:f6 g7:e5 (a colon marks a capture) has been called fatal for Black since about 1910. It is a draw: After 3.a3-b4, for example, Black stays safe with 3...e5-d4, a move that the manual also mentions. The draw was verified with two verifying programs and in Lean. The supplementary text gives details and covers 778 official tournament openings.

## Outlook

Tournaments use additional draw rules. For example, a game is drawn when a position occurs three times or when both sides move only kings for 15 moves without a capture. We left them out, and they cannot change the result: A player who never loses still never loses when some games are ended early as draws. This covers the official Russian rules and the rules of both international federations for the 64-square board (*9*, *10*, *33*). It does not cover rules that award a win on points, nor related games such as pool checkers. The method should extend to such games because their boards are no larger. International draughts is a much greater challenge: It is played on 100 squares and has more than $10^{12}$ times as many positions (*25*). But computing endgame tables is becoming much faster: One graphics card needed only 37 minutes for all our Brazilian endgame tables with up to 8 pieces. We intend to find out how far these methods can go on the larger board.

## Acknowledgments

**Funding:** The work was paid for by Victor N. There was no outside funding.

**Author contributions:** Conceptualization: Victor N., Vasily N. Methodology and software: Victor N. Resources: Victor N., Vasily N. (game collection, table of openings). Validation: Vasily N. (tests of the endgame tables and the player), Victor N. Writing (review and approval): Victor N., Vasily N.

**Competing interests:** Vasily N. is the author of Edeon, a draughts program that may benefit from this work. Victor N. is his son and contributes to Edeon.

**Data, code, and materials availability:** The certificates of the three statements and the endgame table files for both games, the verifying programs, the logs of those in Lean, all checksums, and instructions for repeating the check are available on Zenodo (*29*, *30*) under the licenses CC BY 4.0 (data) and MIT (programs). The programs that computed the endgame tables and searched for the proof will be released when the paper appears in a journal.

**Use of AI:** All programs were written by AI systems under the direction of Victor N.: the endgame tables, the search, and the first verifying program by Claude Opus 5.5 (Anthropic), with contributions to the endgame tables by GPT-6.1 Sol and GPT-6.2 Sol (OpenAI); the second verifying program by GPT-6.3 Astra (OpenAI); its faster version, the third verifying program, and those in Lean by Claude Opus 5.6 (Anthropic); and the player by Claude Opus 5.5 and Claude Opus 5.6 (Anthropic). Claude Opus 5.6 adapted the programs to Brazilian draughts and wrote the new ones for it. GPT-6.3 Astra and Gemini 4 Neon (Google) reviewed the description of the method. Claude Opus 5.6 drafted this manuscript and the supplementary text and wrote the code that generated the figures; both authors read and approved the text. The authors take full responsibility for the content.

## Supplementary Materials

Materials and Methods; Supplementary Text; Tables S1 to S10; References

# Supplementary Materials for “Russian and Brazilian draughts are solved”

Victor Naumik, Vasily Naumik

**This file contains:** Materials and Methods; Supplementary Text; Tables S1 to S10; References

## Materials and Methods

Sections 1 to 9 and S4 to S7 describe Russian draughts unless they say otherwise. “Our main result” there means the result for Russian draughts. Section 10 gives what differs for Brazilian draughts.

### 1. Rules of Russian draughts

Russian draughts is played on the 32 dark squares of an 8 by 8 board; a1 is dark. Each side starts with 12 men on its first three rows. White moves first. The rules used here are the official ones (*1*), except for the clauses that end a game as a draw by repetition or by counting moves (section S3 shows that the result holds with these clauses as well).

- A **man** moves one square diagonally forward onto an empty square. It captures in all four diagonal directions by jumping over an adjacent enemy piece onto the empty square directly behind it.
- A **king** moves any number of empty squares along a diagonal. It captures the first piece it meets on a diagonal if that is an enemy piece and the square behind it is empty, and it lands on any empty square behind the captured piece, up to the next piece or the edge of the board. If a further capture is possible from some of these landing squares, the king must choose one of those.
- **Capturing is compulsory.** If several captures are possible, any of them may be chosen. There is no rule to take the largest number of pieces. A capture continues with the same piece for as long as a further capture is possible.
- **Captured pieces stay on the board until the move ends.** They cannot be jumped twice, and they block the way. The squares that the capturing piece has left count as empty.
- A man that reaches the last row becomes a king. If this happens during a capture, it becomes a king at once and goes on capturing as a king if it can.
- A player who has no legal move loses. This includes a player who has no pieces.
- A game that never ends is a draw.

### 2. Positions, values, and strategies

A position is a placement of the pieces together with the side to move. All programs store it from the point of view of the side to move: as three sets of squares $(W, B, K)$, where $W$ holds the pieces of the side to move, $B$ the pieces of the opponent, and $K$ the kings of both. When Black is to move, the board is turned by 180 degrees, so the side to move always moves up. A position and its turned twin with colors exchanged have the same value.

Squares are numbered from 0 to 31, seen from the side to move. Row $r$ (0 to 7, upward) holds the squares $4r$ to $4r + 3$ from left to right. With White to move, a1 is 0, c1 is 1, b2 is 4, and h8 is 31. Square $s$ is bit $s$ of a 32-bit mask. After a move, square $s$ becomes $31 - s$, and $W$ and $B$ are exchanged. At the start of the game, $W$ = 00000FFF, $B$ = FFF00000, and $K$ = 0 in hexadecimal notation. A position is possible if $W$ and $B$ have no square in common, $K$ lies within them, each side has 1 to 12 pieces, $W$ has no man on 28 to 31, and $B$ has no man on 0 to 3.

Let $S(P)$ be the finite set of positions that can arise from $P$ by one legal move, each seen from the opponent’s side. A play is a sequence of positions, each from $S$ of the one before. A play that reaches a position with $S(P) = \varnothing$ is lost for the side to move there. An infinite play is a draw. Apart from this, nothing about the history of a play matters.

Let (Win, Lose) be the least pair of sets such that $P$ is in Win if some $Q \in S(P)$ is in Lose, and $P$ is in Lose if every $Q \in S(P)$ is in Win. In particular, a position without moves is in Lose. The two sets are disjoint. We write $v(P) = 2$ for positions in Win, $v(P) = 0$ for positions in Lose, and $v(P) = 1$ for all others, the draws. It follows that

$$v(P) = \max_{Q \in S(P)} \left(2 - v(Q)\right) \ \text{ if } S(P) \neq \varnothing, \qquad v(P) = 0 \ \text{ otherwise.} \tag{1}$$

**Lemma 1 (safe positions).** Fix a player X. Call a position safe for X if X is to move and $v \geq 1$, or if the opponent is to move and $v \leq 1$. From every safe position, X has a strategy that never loses. From every other position, the opponent can force a win.

*Proof.* If X is to move and $v(P) \geq 1$, then by (1) some $Q \in S(P)$ has $v(Q) \leq 1$, which is safe for X. If the opponent is to move and $v(P) \leq 1$, then either the opponent has no move and X has won, or by (1) every $Q \in S(P)$ has $v(Q) \geq 1$, which is safe for X. So X can stay among safe positions for as long as the play lasts. X never faces a position without a move, because such a position has $v = 0$ and is not safe with X to move. The play is therefore won or infinite.

For the second part, note that Win and Lose can be built up in steps, starting from the positions without moves. A position that is not safe for X is in Lose if X is to move and in Win if the opponent is to move. From a position of Lose, every move of X leads to a position of Win that entered earlier. From a position of Win, the opponent has a move to a position of Lose that entered earlier. The steps cannot go down forever, so X runs out of moves. ∎

## 3. Endgame tables

**Classes.** Positions are grouped into classes by the number of men and kings on each side, with the side to move named first. In “3m1k v 4m1k”, the side to move has three men and one king. Within a class, the positions are numbered without gaps by combinatorial ranks: first the men on their own back row, then the other men of each side, then the kings of each side. A class and the class with the sides exchanged are computed together.

**Complete endgame tables.** We computed the value (win, draw, or loss for the side to move) of every position with 2 to 8 pieces and at most six on a side by retrograde analysis (*2–4*). Classes are taken in an order in which every capture and every promotion leads to a class that is already finished. A position is a win if one move leads to a loss and a loss if all moves lead to wins; whatever remains is a draw. No distance to the win is stored. The program ran on a graphics card.

**Bounds for 9 pieces.** The proof uses only the 24 classes with at most six pieces on a side and at most two kings on the board, 198,067,653,856 positions, and treats every position with more kings as unknown. Each class was solved twice. In the first run, every unknown position counts as a win for one fixed side, no matter whose turn it is there; in the second run, it counts as a win for the other side. The two results enclose the true value of every position. Endgame table entries are therefore intervals $(l, h)$ with $0 \le l \le h \le 2$. For 57% of the stored positions with 9 pieces, the two bounds are equal, so the value is known exactly.

**Files.** The proof uses 414 endgame table files with 12,517,530,312 bytes (Table S1). A compact format stores only the positions in which the side to move has no capture. Positions with a capture are resolved by playing out all captures, which leads to classes with fewer pieces. Positions with two or three pieces are also stored uncompressed, and these files take precedence.

The endgame tables are complete for 2 to 7 pieces; with 8 pieces, only seven against one is missing. They do not say how many moves a win takes, and rules that end a game by counting moves or by repetition are not taken into account. A position without a file counts as unknown.

**Table S1. The endgame table files used by the proof.**

| Pieces | Files | Bytes | Positions | Content |
| --- | ---: | ---: | ---: | --- |
| 2 to 3 (uncompressed) | 16 | 49,880 | (contained in the next row) | values |
| 2 to 6 | 155 | 51,218,408 | 2,571,945,320 | values |
| 7 | 104 | 548,695,576 | 34,243,113,624 | values |
| 8, at most six on a side | 115 | 5,616,724,336 | 378,018,103,041 | values |
| 9, at most six on a side and two kings | 24 | 6,300,842,112 | 198,067,653,856 | bounds |
| Sum | 414 | 12,517,530,312 | 612,900,815,841 | |

**The function T.** The verifiers read the endgame tables only through a function $T$ that returns an interval for a position $P$. It takes these steps in this order:

1. If the side to move has no pieces, return $(0, 0)$.
2. If $P$ has more than 9 pieces, return $(0, 2)$, which means unknown.
3. If the side to move has no legal move, return $(0, 0)$.
4. If the side to move has a capture, let $(l_Q, h_Q) = T(Q)$ for every $Q \in S(P)$ and return $\left(\max_Q(2 - h_Q),\ \max_Q(2 - l_Q)\right)$.
5. Otherwise return the stored interval if there is a file for the class of $P$, and $(0, 2)$ if there is none.

Step 4 ends because every capture removes a piece.

**The number of a position.** The rest of this section describes the compact files in enough detail to write a reader for them.

A class has $w$ men and $x$ kings for the side to move and $b$ men and $y$ kings for the opponent. Let $f = 32 - w - b$, and let $C(n, k)$ be the binomial coefficient, which is 0 for $k > n$. The rank of a set of squares within a larger set $U$ is the sum of $C(p_i, i)$ over its elements in increasing order, $i = 1, 2, \ldots$, where $p_i$ is the number of squares of $U$ below the $i$-th element.

A class is divided into parts $(a, c)$, in the order $a = 0$ to 4 and, for each $a$, $c = 0$ to 4. In part $(a, c)$, the side to move has $a$ men on squares 0 to 3, and the opponent has $c$ men on squares 28 to 31. The part has $C(4, a)\, C(24, w - a)\, C(4, c)\, C(24 - w + a, b - c)\, C(f, x)\, C(f - x, y)$ positions. The number of a position is the size of all earlier parts plus its number within the part. The latter has six digits. Their bases are the six factors just given, and the most significant digit comes first. The digits are the ranks of

1. the own men on 0 to 3 within these four squares,
2. the other own men within 4 to 27,
3. the enemy men on 28 to 31 within these four squares,
4. the other enemy men within the squares 4 to 27 that hold no own man,
5. the own kings within all squares that hold no man,
6. the enemy kings within all squares that hold neither a man nor an own king.

**Layout of a compact file.** All numbers are little-endian.

- Bytes 0 to 3 are the characters EQB2 or EQB3. Bytes 4 to 7 are $w$, $x$, $b$, and $y$. Bytes 8 to 11 hold the number $N$ of codes and bytes 12 to 15 the number of blocks. A block covers 65,536 positions.
- EQB3 has 16 further bytes, of which the first is $s$. In EQB2, $s = 8$.
- $N$ codes of 14 bytes follow: $r$, $d$, six bytes “bits,” and six bytes “len.” Zeros fill the file up to a multiple of 16 bytes.
- Each block has a header of 16 bytes: three 32-bit numbers $z$, $m_1$, and $m_2$, two bytes $t_1$ and $t_2$, and two unused bytes.
- Each group of $2^s$ positions has one byte, the number of its code. Zeros fill the file up to a multiple of 8 bytes. The data follow.
- At byte $8z$ of the data, the block has a table of $m_1$ bits and then one of $m_2$ bits. A table of $m$ bits takes $8\lceil m/64 \rceil + 8$ bytes, or none if $m = 0$. The name of an endgame table file gives its class, as in 0m1k.0m2k.eq2.

**Reading a value.** Arithmetic is modulo $2^{64}$ (only the mask for $V$ below has 128 bits), constants are hexadecimal, $\oplus$ is the bitwise exclusive or, and $\gg$ is a shift to the right. The function $\text{mix}(x)$ replaces $x$ twice by $(x \oplus (x \gg 32)) \cdot \text{D6E8FEB86659FD93}$ and returns $x \oplus (x \gg 32)$.

For position number $i$ (its number within the class, not within the block) and a table of $m$ bits with byte $t$, let $h = \text{mix}\big((i \cdot \text{9E3779B97F4A7C15}) \oplus (t \cdot 2^{56}) \oplus t\big)$. Let $V$ be the 128 bits of the table that start at bit $((h \gg 32)\,(m - 127)) \gg 32$, where the lowest bit of a byte comes first. Bit $j$ of the table for this position is the parity of the bitwise “and” of $V$ and $\beta \cdot 2^{64} + (\alpha \text{ or } 1)$, where $\alpha = \text{mix}(h + (2j + 1) \cdot \text{A0761D6478BD642F})$ and $\beta = (\alpha \cdot \text{E7037ED1A0B428DB}) \oplus (\alpha \gg 29)$.

Take the code of the group of $i$. If $r > 0$ and $m_1 = 0$, the value is $d$. If $r > 0$ and $m_1 > 0$, let $q$ be the top six bits of $h \cdot \text{8EBC6AF09C88C6E3}$, with $h$ from the first table. If bit $j$ of the first table differs from bit $j$ of $q$ for some $j < r$, the value is $d$. In all other cases, read bits 0, 1, and so on of the second table. After $n$ bits, starting with $n = 0$, they form a number $v$ in which bit $j$ has the weight $2^j$. The value is the $u$ with $\text{len}[u] = n$ and $\text{bits}[u] = v$, as soon as there is one. Values that do not occur have 255 in “len,” and a “len” of 0 occurs only if there is a single value. The values 0 to 5 stand for the intervals $(0, 0)$, $(0, 1)$, $(0, 2)$, $(1, 1)$, $(1, 2)$, and $(2, 2)$. For a position with a capture, the result has no meaning.

## 4. The search

**Questions.** The search answers questions of the form “Can the side to move win?” and “Can the side to move at least draw?” A draw is proven by a “no” to the first and a “yes” to the second.

**Manager.** One program keeps a tree of open questions. It chooses the next one by proof numbers, which estimate how much work a “yes” and a “no” would still take (*5*, *6*). It hands the question to a worker with a limit of 10 million positions. If the limit is reached, the manager splits the position into its moves and goes on. Everything that changes the tree is appended to a log, so the search can be stopped and resumed at any time.

**Workers.** A worker answers one question by depth-first proof-number search (df-pn) (*7*), down to the endgame tables. A position that repeats on the current line is counted as a draw. An answer that relies on such a repetition may be valid only for this line. The worker therefore tests whether the claims behind every finished answer follow from one another (section S1) and searches again whatever fails. It then writes the claims that support the answer to a file.

**Guidance.** When a position is met for the first time, a small neural network predicts, for both questions, the likely answer and the work needed to prove it. These predictions set the starting proof numbers. The neural network has 128 inputs (men and kings of each side on 32 squares) and layers of 256, 16, and 16 units. It was trained on about 600 million positions from earlier searches. The idea of learned starting numbers goes back at least to 2004 (*8*).

Table S2 covers the final search only, not the earlier searches on which the neural network was trained. It ran on one laptop (section S9).

**The effect of the neural network.** We repeated the search for statement 2 and two further facts that certificate 2 also proves (Black cannot win after 1.c3-b4 f6-g5, and the position after 2.b4-c5 is a draw). With the same settings, it needed 14.3 to 16.4 billion positions; without the neural network, 48.9 billion, 3.0 to 3.4 times as many. All answers were the same.

None of this needs to be correct for the result to hold. A mistake in the search can only produce claims that the verifiers refuse.

**Table S2. The search.** Search time is the number of minutes in which the manager reported running tasks. It leaves out pauses, in which the laptop did other work.

| | Statement 1 | Statement 2 | Statement 3 | Sum |
|---|---:|---:|---:|---:|
| Tasks | 8,051 | 2,843 | 14,136 | 25,030 |
| Positions searched | 51,000,439,305 | 16,380,927,617 | 96,499,658,332 | 163,881,025,254 |
| Search time (minutes) | 258 | 82 | 517 | 857 |
| Thread hours | 49.1 | 15.6 | 99.2 | 163.9 |

## 5. Certificates

The search records more claims than the result needs. From this record, we kept the claims that the first verifier visits. These are the certificates that we describe, check, and publish. The program that selected them need not be trusted: If a needed claim were missing, every verifier would refuse the certificate.

**Claims.** A claim is a statement about a position $P$ with 1 to 12 pieces on each side:

- N, “cannot win”: $v(P) \leq 1$
- H, “at least draws” (holds): $v(P) \geq 1$
- W, “wins”: $v(P) = 2$
- L, “loses”: $v(P) = 0$

W and L claims also have a rank. A rank is a pair of whole numbers, compared by the first number and, if these are equal, by the second. The first is the number of the event that delivered the claim, and the second is its place in the order in which the search found it. Ranks are not distances to the win.

**Local conditions.** Let $R$ be a set of claims. We say that $T$ settles a position $Q$ as “at least a draw” if $T(Q) = (l, h)$ with $l \geq 1$, as “not a win” if $h \leq 1$, as “a win” if $l = 2$, and as “a loss” if $h = 0$. A claim in $R$ about $P$ **follows in** $R$ if

- N: every $Q \in S(P)$ is settled as at least a draw or has an H claim in $R$;
- H: some $Q \in S(P)$ is settled as not a win or has an N claim in $R$;
- W with rank $r$: some $Q \in S(P)$ is settled as a loss or has an L claim in $R$ with a rank below $r$;
- L with rank $r$: every $Q \in S(P)$ is settled as a win or has a W claim in $R$ with a rank below $r$.

If the same position occurs several times with the same kind of claim, one claim is kept; for W and L it is the one with the smallest rank.

**Files.** A certificate consists of a log (log.txt), many proof files (in the folder “claims,” named by a number and the ending prf), and one tree file (claims/tree.bin). All numbers are little-endian. The log holds the checksums of the proof files. Those of the log and the tree file are in the manifest of each check.

- *Log.* A text file with tab-separated columns, counted from 0. Lines with A or C in column 0 name a proof file: column 1 is the number of the event, column 2 the name of the file (or a hyphen if there is none), and column 3 its SHA-256 checksum. Other lines carry no claims.

- *Proof file.* The eight characters EGDBPRF1; four 64-bit numbers that give the counts of N, H, W, and L claims; the N claims and then the H claims with 12 bytes each (the 32-bit masks of $W$, $B$, and $K$); the W claims and then the L claims with 16 bytes each (the three masks and the 32-bit order within the file).
- *Tree file.* Claims that follow inside the manager’s tree, with 24 bytes each: the three masks, a 32-bit field for the kind (0 is L, 1 is N, 2 is H, and 3 is W), and the 64-bit number of the event. Their rank is (event, 0).

## 6. The first verifier

The first verifier reads the list of positions to be proven and the certificate. It computes the SHA-256 checksum of every proof file and every endgame table file and stops if one of them differs from the recorded value. It then starts from the claims about the listed positions and visits every claim they need. For N and L claims, these are the claims about all moves that $T$ does not settle. For H and W claims, nothing further is needed if $T$ settles some move favorably; otherwise, the verifier takes the first suitable successor in increasing order of $(W, B, K)$, read as numbers. Every visited claim must describe a possible position and must follow in the set of visited claims. A single failure means that the whole check fails. An N claim leads only to H claims and an H claim only to N claims, so every claim visited for our three statements is an N or H claim (Table S3). No W or L claim, and thus no rank, is used.

The verifier has its own move generator. The program has about 900 lines, of which about 80 test a claim. It shares about 2000 further lines with the search: the board, the numbering of positions, and the reading of files.

**Table S3. The claims in the certificates.** The first verifier visited all of them.

| | Statement 1 | Statement 2 | Statement 3 | Sum |
|---|---:|---:|---:|---:|
| N, cannot win | 159,578,011 | 72,671,069 | 213,711,090 | 445,960,170 |
| H, at least draws | 320,644,725 | 151,577,798 | 427,751,183 | 899,973,706 |
| Sum | 480,222,736 | 224,248,867 | 641,462,273 | 1,345,933,876 |
| Refused | 0 | 0 | 0 | 0 |

The sums add three separate certificates, so a position that occurs in two of them is counted twice.

## 7. The second verifier

The second verifier was written by a different AI system (section S8) from the written description of the method and of the endgame table format. It has its own move generator, numbering of positions, and endgame table reader, and it contains no code from the search, the first verifier, or the programs that computed the endgame tables.

It follows the same rule as the first verifier but tests only what a draw needs. It visited 480,222,736, 206,104,952, and 641,462,273 claims for the three statements, 1,327,789,961 in all, without a failure. For statement 2, the first verifier was also asked about the two further facts named in section 4, whose claims the second did not need.

**Scan of the endgame tables.** The endgame tables themselves were tested as well (Table S4). An entry $(l, h)$ is read as an H claim if $l \geq 1$ and as an N claim if $h \leq 1$. For each such claim, the test generated all moves, resolved captures by the rules, and confirmed that the claim follows from what the endgame tables say about the positions one move later. By theorem S2, all these claims are then true, no matter how the endgame tables were computed, and so are the claims of the certificates that rest on them. The test does not show that every win in the endgame tables is a win, which a draw does not need.

A faster version of the second verifier tested all 398 classes without a failure. It shares the decoder of the files and some other parts with the second verifier and is therefore not a further independent program. For each class, a checksum over all decoded values was equal to that of the first verifier, so both verifiers and the scan worked with the same values. The 16 uncompressed files, which only the first verifier reads, agree with the compact files on every position without a capture. The verifier written in Lean (section 8) tested all 398 classes again on another computer, also without a failure.

**Table S4. The scan of the endgame tables.** Positions with a capture are not stored. “Unknown” entries claim nothing.

| Pieces | Positions | Without a capture | Of these unknown | Failures |
| --- | ---: | ---: | ---: | ---: |
| 2 | 3,488 | 2,992 | 0 | 0 |
| 3 | 196,032 | 146,920 | 0 | 0 |
| 4 | 6,209,316 | 3,915,078 | 0 | 0 |
| 5 | 139,450,808 | 71,572,830 | 0 | 0 |
| 6 | 2,426,085,676 | 987,229,348 | 0 | 0 |
| 7 | 34,243,113,624 | 10,838,400,248 | 0 | 0 |
| 8 | 378,018,103,041 | 85,564,852,699 | 0 | 0 |
| 9 | 198,067,653,856 | 43,926,373,327 | 9,849,263,772 | 0 |
| Sum | 612,900,815,841 | 141,392,493,442 | 9,849,263,772 | 0 |

## 8. Further checks

**A third verifier.** To test whether our description is sufficient, a new session of an AI system (Claude Opus 5.6) wrote another verifier from the text of this supplement, without seeing our source code. It has 179 lines of C++. It accepted all three certificates and visited the same numbers of claims as the second verifier, without a failure. Where the text had been unclear, we have since completed it. This check was made inside the project, and the expected number of claims was known.

**Rules of movement.** The number of move sequences of a given length from the starting position is a common test of a move generator. That of the search gives the published numbers for all lengths up to 12, where there are 545,059,387 sequences (*9*). This count treats two captures by a man as different moves if they take the same pieces in a different order. When moves that lead to the same position are counted once, there are 544,770,444 sequences, and the first and the third verifier give the same number. The second verifier gives the published numbers up to length 11, and on 5574 further positions its moves led to the same positions as those of pydraughts (*10*), a program written by others.

**A verifier with a proof of soundness.** We also wrote a verifier in Lean 4 (*11*) together with a theorem about it: If the program answers yes to its questions about the endgame tables and the three certificates, the starting position has the value 1 under the formal rules of section S1. The theorem assumes nothing about the endgame tables, whose entries are treated as claims (theorem S2), or about the files: Whatever the parts that read the files deliver is tested. Lean accepted the proof, which rests on its three standard axioms, and a separate program, nanoda, accepted it as well.

On 23 December 2026 the program tested all 398 compact endgame table files and then the three certificates in a single run. It went through all 612,900,815,841 positions, tested every one without a capture, and found no failure. It then accepted all 1,345,933,876 claims of the certificates. What must be trusted here is that the formal rules are those of the game, and that Lean with its compiler and runtime library, the C compiler, the operating system, and the computer worked correctly.

**The formal rules.** The rules written in Lean (section S1) were tested in three ways. First, they were compared clause by clause with the Russian rules of 2022 and with the texts of both international federations; no difference was found. Second, a move generator was written from the rule texts alone; it gave the same moves in 623,234 positions, and it noticed each of 20 rules that were broken on purpose. Third, seven programs by other authors (SiDra, KestoG, the rules of lidraughts.org, py-draughts, checkers-engine, ck-engine, and scan64; the last two share an author) gave the same moves in 349,859 positions. Both authors read the formal rules and found no error: one of them the file itself, the other, a Master of Sport in draughts, its explanations in Russian with examples.

**Endgame tables computed by others.** We compared our endgame tables with those of two programs that were written by others. Taiga gives the same numbers of wins, draws, and losses in all 259 classes with 2 to 7 pieces. Aurora, which stores a value only if neither side can capture, gives the same value for all 27,544,551,961 positions with 8 pieces that both contain.

**Damaged proofs.** To see whether the verifiers notice errors, we damaged small proofs on purpose. For the second verifier, we removed or changed each of 225 claims in turn. A separate calculation found that 384 of the 450 damaged proofs no longer hold; all of these were refused. The verifier in Lean also refused all 384. Of 32 faults put into the program that scans the endgame tables, 31 were noticed; the remaining one did not change any result.

## 9. The player

The player stores 480,940,710 positions with an N claim, with the opponent to move. Its only rule is to move to a position that has such a claim, that the endgame tables give as at most a draw for the opponent, or in which the opponent cannot move. As White it always opens 1.c3-b4. Among the safe moves, it prefers known wins and then positions that are difficult for the opponent.

We tested, for every stored position and every move of the opponent, that a safe answer exists, and found no gap. The player then played 34,056 games, most of them against random moves and 56 of them against our own search program. It won 33,635, drew 421, and lost none.

## 10. Brazilian draughts

**Rules.** The rules are those of the World Draughts Federation for the Brazilian version (*12*). They differ from section 1 in two points. (i) A player who can capture must choose a capture that takes at least as many pieces as any other capture open to that player. Men and kings count the same. Among captures of equal size, the choice is free. (ii) A man that reaches the last row during a capture and can go on capturing as a man must do so and remains a man. If it cannot, its move ends there and it becomes a king. The count in (i) is made with rule (ii) in force. Limits on the number of moves were left out, as in section 1; section S3 applies to them as well.

**What carries over.** Sections 2, 5, S1, and S2 use the rules only through the set $S(P)$. Every position still has finitely many moves, every capture removes a piece, and a player without pieces has no move, so Lemmas 1 and 2 and theorems S1 and S2 hold unchanged. The starting position, White’s seven first moves, and the move 1...f6-g5 are the same, so the deduction in section S2 applies word for word. Classes with seven against one have files here; positions with 9 pieces and more than six on a side have none, so $T$ returns $(0, 2)$. The formats are those of sections 3 and 5, except that the endgame table files begin with BRB3 and the proof files with BRAZPRF1, and there are no uncompressed files.

**What was changed.** All programs have new code for the moves; the rest goes back to the programs for Russian draughts. All new code was written by Claude Opus 5.6. The search and the first verifier share one reader for the endgame tables, and the test of the endgame tables and the second verifier share another. For each of the 430 classes, the checksums over all values decoded by the two readers were equal. There is no counterpart to the third verifier.

**Endgame tables.** Table S5 lists the 430 files, 10,520,209,648 bytes in all. They also have the 32 classes with seven pieces against one, so they are complete for 2 to 8 pieces. For 9 pieces, the two bounds are equal in 75% of the entries. All classes were tested as in section 7, with no failure.

**Table S5. The endgame tables for Brazilian draughts and their test.**

| Pieces | Files | Positions | Without a capture | Of these unknown | Failures |
| --- | ---: | ---: | ---: | ---: | ---: |
| 2 to 6 | 155 | 2,571,945,320 | 1,062,867,168 | 0 | 0 |
| 7 | 104 | 34,243,113,624 | 10,838,400,248 | 0 | 0 |
| 8 | 147 | 403,190,250,561 | 98,078,904,059 | 0 | 0 |
| 9, at most six on a side and two kings | 24 | 198,067,653,856 | 43,926,373,327 | 5,059,118,566 | 0 |
| Sum | 430 | 638,072,963,361 | 153,906,544,802 | 5,059,118,566 | 0 |

**Search and certificates.** The three statements are those for Russian draughts (Table S6). Statement 3 was searched without hints for the first 52 billion positions, which settled 1.g3-h4 f6-g5. For the other five moves, the replies from the Russian proof were then given preference: 1.a3-b4 b6-a5, 1.c3-d4 h6-g5 (for a short time b6-c5), 1.e3-d4 h6-g5, 1.e3-f4 b6-a5, and 1.g3-f4 b6-a5. The neural network was the one trained on Russian draughts.

**Table S6. Search and check for Brazilian draughts.**

| | Statement 1 | Statement 2 | Statement 3 | Sum |
| --- | ---: | ---: | ---: | ---: |
| Tasks | 8,075 | 5,560 | 16,352 | 29,987 |
| Positions searched | 57,903,591,009 | 37,948,452,520 | 117,557,578,232 | 213,409,621,761 |
| Claims in the certificate, all visited by both verifiers | 405,610,126 | 150,301,422 | 586,008,935 | 1,141,920,483 |
| Refused | 0 | 0 | 0 | 0 |

**The verifier in Lean.** The verifier of section 8 was adapted to the Brazilian rules. Only the rules (i) and (ii), the move generator for captures, and the proof that it follows these rules are new; the rest is shared with the verifier for Russian draughts. On 23 and 24 December 2026 the program went through all 638,072,963,361 positions of the 430 classes, tested every one without a capture, and then accepted all 1,141,920,483 claims of the three certificates, without a failure. What must be trusted is the same as in section 8.

**Tests of the rules.** The formal rules were compared with the official texts of both international federations and of the Brazilian federation (CBD); no difference in the legal moves was found. A literal transcription of them gave the same moves as four programs by other authors (the rules of lidraughts.org, py-draughts, Soberana, and polish-draughts-java) in 157,984 positions. A further program, mc906-project, gave other moves in 4377 positions: It treats the square on which a capture starts as occupied while the piece is moving, a point that the official text does not state in words. The move generators of the search, the first verifier, and the second verifier gave the same moves on 1,000,000 positions, and that of the second verifier the published number of 105,491,257 sequences of 11 moves. When rule (i) or rule (ii) was switched off, the second verifier refused certificate 2, and the test of the endgame tables failed.

# Supplementary Text

## S1. Why a set of claims that follow from one another is true

The definitions, lemmas, and theorems of sections 2, S1, S2, and S3 have been formalized in the proof assistant Lean 4 (*11*), which accepted all proofs. They rest on Lean’s three standard axioms only. The rules of section 1 were also written in Lean, as a player would state them, and a move generator was proven to give exactly the legal moves. Whether the formal rules are those of the rule book cannot be proven; section 8 describes how we tested it.

**Lemma 2.** Assume that every stored endgame table entry $(l, h)$ satisfies $l \leq v(P) \leq h$. Then $T(P) = (l, h)$ satisfies $l \leq v(P) \leq h$ for every position $P$.

*Proof.* This is clear for steps 1, 2, 3, and 5 of $T$. For step 4 we use induction on the number of pieces. If $l_Q \leq v(Q) \leq h_Q$ for every $Q \in S(P)$, then by (1) the value $v(P) = \max_Q(2 - v(Q))$ lies between $\max_Q(2 - h_Q)$ and $\max_Q(2 - l_Q)$. ∎

**Theorem S1.** Assume that every stored endgame table entry is a correct interval. Let $R$ be a set of claims such that every claim in $R$ follows in $R$. Then every claim in $R$ is true.

*Proof.* **Wins and losses.** We use induction on the rank. The ranks are well ordered. Consider an L claim about $P$ with rank $r$. If $P$ has no moves, then $v(P) = 0$. Otherwise every $Q \in S(P)$ is settled by $T$ as a win, so $v(Q) = 2$ by Lemma 2, or it has a W claim with a smaller rank, so $v(Q) = 2$ by induction. By (1), $v(P) = 0$. Consider a W claim about $P$ with rank $r$. Some $Q \in S(P)$ is settled as a loss or has an L claim with a smaller rank. In both cases $v(Q) = 0$, and $v(P) = 2$ by (1).

**Draws.** Fix a player X. Let $I$ be the set of all positions with X to move that have an H claim in $R$ and all positions with the opponent to move that have an N claim in $R$. We describe a strategy for X that starts at a position in $I$ and never loses.

- If X is to move at $P \in I$, the H claim follows in $R$. So there is a move to some $Q$ that $T$ settles as not a win or that has an N claim. X makes this move. In the first case, $v(Q) \leq 1$ by Lemma 2, so $Q$ is safe for X, and from now on X plays the strategy of Lemma 1. In the second case, $Q \in I$.
- If the opponent is to move at $P \in I$ and has no move, X has won. Otherwise the opponent moves to some $Q$. Because the N claim follows in $R$, either $T$ settles $Q$ as at least a draw, so that $Q$ is safe for X and X switches to the strategy of Lemma 1, or $Q$ has an H claim and is in $I$.

A play in which X follows this strategy stays in $I$ forever and is a draw, or ends with the opponent unable to move, or reaches a safe position, from which X never loses. So X has a strategy that never loses from every position in $I$. If X is to move, this means $v \geq 1$ by the second part of Lemma 1, so every H claim is true. Now consider an N claim about $P$. Every $Q \in S(P)$ is settled as at least a draw or has an H claim, so $v(Q) \geq 1$, and $v(P) \leq 1$ by (1). ∎

The theorem assumes correct endgame tables. For N and H claims, a test of the endgame tables can replace this assumption.

**Theorem S2.** Let $R_0$ be a set of N and H claims such that every claim in $R_0$ follows in $R_0$. Suppose that every stored entry passes this test: If $l \geq 1$, then some $Q \in S(P)$ has $h_Q \leq 1$, and if $h \leq 1$, then every $Q \in S(P)$ has $l_Q \geq 1$, where $(l_Q, h_Q) = T(Q)$. Then every claim in $R_0$ is true, and so is “at least draws” wherever $l \geq 1$ and “cannot win” wherever $h \leq 1$ in $T(P) = (l, h)$.

*Proof.* Let $T_0$ be the function $T$ without any endgame table file. Let $R$ contain the claims of $R_0$ and, for every position $P$ with at least one piece for the side to move and $T(P) = (l, h)$, an H claim if $l \geq 1$ and an N claim if $h \leq 1$. We show that every claim in $R$ follows in $R$ with $T_0$ in place of $T$.

- *Claims of $R_0$.* Wherever $T$ settled a position, this position now has a claim of its own, or its side to move has no pieces and $T_0$ settles it.
- *P has no legal move.* At most an N claim arises, and there is nothing to check.
- *P has a capture and at most 9 pieces.* By step 4, $l \geq 1$ means that some $Q \in S(P)$ has $h_Q \leq 1$, and $h \leq 1$ means that every $Q \in S(P)$ has $l_Q \geq 1$. These positions have the claims needed or are settled by $T_0$.
- *P has a stored entry.* This is what the test confirms.
- *All other positions.* $T(P) = (0, 2)$, and no claim arises.

$T_0$ reads no endgame table, so theorem S1 applies to $R$ without any assumption about the endgame tables. ∎

The three final checks visited only N and H claims, and each of these claims follows from others or from the endgame tables. Theorem S2 therefore applies to them once the endgame tables have passed the test. A position that is drawn but stored as a win passes the test, so the theorem says nothing about wins in the endgame tables. It also shows why errors cannot support one another here: A player who always has a safe move never runs out of moves.

**Repeated positions.** The value of a position does not depend on how it was reached, and the certificate does not mention paths. The graph-history interaction problem (*13*, *14*) and the possibility that df-pn runs in circles (*15*) can slow the search or make it deliver claims that the verifiers refuse. They cannot make a false claim pass.

## S2. From three statements to the starting position

Let $S_0$ be the starting position with White to move. It has seven successors. Let $P_1$ be the one after 1.c3-b4, with Black to move, and let $P_2$ be the position after 1.c3-b4 f6-g5, with White to move.

1. The first certificate proves an N claim about $P_1$, so $v(P_1) \leq 1$. White can move to $P_1$, so $v(S_0) \geq 1$ by (1).
2. The second certificate proves an N claim about $P_2$, so $v(P_2) \leq 1$. Black can move from $P_1$ to $P_2$, so $v(P_1) \geq 1$.
3. The third certificate proves H claims about the six other successors of $S_0$, so each of them has $v \geq 1$. In these positions Black is to move, so “Black at least draws” says the same as “White cannot win.”

By 2 and 3, all seven successors of $S_0$ have $v \geq 1$, so $v(S_0) \leq 1$ by (1). Together with 1, $v(S_0) = 1$: The game is a draw. A separate program generates the successors of $S_0$ and $P_1$ and confirms that the positions proven are the ones named here. The second verifier does the same with its own move generator.

The strategies come from the claims. White opens 1.c3-b4 and then follows the first certificate. Black answers 1.c3-b4 with f6-g5 and follows the second, and answers any other first move as the third says. To follow a certificate means to choose a move that the endgame tables settle favorably or that leads to a position with an N claim. Then play stays among the claims that were checked. When play enters the endgame tables, the scan of section 7 ensures that the endgame tables themselves always show a safe move.

## S3. Other draw rules

Consider any rules that differ from ours only in that they end some plays earlier as draws, automatically or when a player claims it. The legal moves, the loss of a player who cannot move, and the draw by infinite play stay the same. A strategy that never loses under our rules never loses under these rules either: Every play ends as before, is ended earlier as a draw, or is infinite. So the starting position is a draw under all such rules. They include the Russian rules in the editions of 2013, 2019, and 2022 (*1*), with their limits of 15 or 25 king moves, of 5, 30, or 60 moves without a change of material, of 15 moves with three kings against one, and of 5 moves against a king on the main diagonal, and with the draw by threefold repetition. Positions that the referee declares clearly drawn end in the same way. The rules of the World Draughts Federation (*12*) and of the International Draughts Federation (*16*) for the 64-square board are included as well. They do not include rules that award a win on points when a limit of moves is reached. Losses that do not come from the board, by resignation, on time, or as a penalty, are outside our model. The results concern the Russian and the Brazilian version, each from the normal starting position. Tournaments may start from other positions.

Wins are different. A position that is won under our rules may be drawn under a rule that counts moves.

## S4. What the result assumes

**Table S7. Assumptions for Russian draughts.** For Brazilian draughts, the assumptions are the same, but there is no comparison with endgame tables computed by others and no counterpart to the third verifier, and the authors have not read the formal rules.

| Assumption | Evidence |
| --- | --- |
| The rules are stated and programmed correctly | The official texts and seven programs by others, compared with the formal rules; published counts of move sequences; endgame tables equal to those of Aurora and Taiga where they can be compared; separate move generators in the search and in all verifiers |
| Each stored H or N entry of the endgame tables is right | Two full tests by two separate programs (sections 7 and 8, theorem S2) |
| Lean and its compiler work correctly, or the second verifier does what section 7 says, or the first does what section 6 says and the H and N entries of the endgame tables are right | A verifier whose acceptance is proven in Lean to imply the result; two programs with no common code; a third, written from this text; tests with damaged proofs and with faults put into the test of the endgame tables (section 8) |
| The files checked are the files published | SHA-256 checksums of all proof and endgame table files |
| Compilers, processors, and memory worked | The certificates were checked by programs in different languages on three different computers |

Table S7 lists what the result assumes. We do not claim values for positions that were not listed or visited, shortest wins, or a solution of every position. Nobody outside the project has repeated the check so far.

## S5. Openings

Of the certificates of this section, the record holds only the one for the line 3.a3-b4 e5-d4 of the fatal opening.

**Openings drawn by lot.** To avoid early draws, tournaments often start from positions drawn from a list. The official table of the International Draughts Federation (*17*) contains 778 different positions. Of these, 370 can arise from the starting position; in the other 408, the position has been set up in a way that cannot arise in a game. The first verifier accepted proofs that all 778 are draws. Most of these proofs also use endgame tables with 10 and 11 pieces that were not tested in the way described in section 7, so they do not reach the standard of our main result, which does not depend on them.

**Lost with the second move.** Litvinovich and Negra (*18*) name two openings in which the second move already loses: White loses after 1.g3-h4 b6-a5 2.e3-d4, with 2...c7-b6 as the main reply (p. 232, according to the grandmaster V. Gorodetsky), and Black after 1.a3-b4 b6-a5 2.e3-d4 d6-e5, because of 3.f2-e3 (p. 168). Our searches support both verdicts with the same moves. The first verifier visited 138,843,567 and 82,341,630 claims and refused none. The second verifier does not test wins. These two wins are proven for rules that do not count moves, and they rest on wins in the endgame tables, which the scan does not confirm.

**The fatal opening.** Litvinovich and Negra (*18*) report (p. 139) that Black’s system 1.c3-d4 f6-e5 2.d4:f6 g7:e5 has carried the name “fatal opening” (in Russian, *gibelnoe nachalo*) since analyses by V. I. Shoshin published in 1909 and 1910. They do not say that it is lost. We proved that it is a draw. White cannot win after any of the seven third moves; the following replies hold: 3.a3-b4 e5-d4, 3.b2-c3 h8-g7, 3.d2-c3 e5-d4, 3.e3-f4 h8-g7, 3.e3-d4 e5:c3, 3.g3-h4 e5-d4, and 3.g3-f4 e5:g3. Black cannot win either, because White at least draws with 3.g3-f4. The first and the second verifier and the one in Lean accepted all eight certificates, 461,744,257 claims in all. The manual (p. 140) also gives 3.a3-b4 e5-d4 but calls Black’s position difficult after 4.e3:c5 b6:d4 5.d2-c3 h8-g7 6.c3:e5 d6:f4 7.g3:e5 e7-f6 8.h2-g3 f6:d4 9.g3-f4. In our certificate, Black holds with 9...f8-e7.

## S6. Comparison with checkers and Italian draughts

The proof of checkers (*19*) and ours have the same form at the first move. In checkers, the side that starts also has seven first moves. One of them (09-13 in checkers notation) was proven to be an exact draw, and the six others were proven to give at most a draw to the side that moves first. The proofs differ in what is kept and what must be trusted (Table S8). Italian draughts (*20*) was solved with the same kind of certificate as ours. Its author applied the same test to the endgame tables with 2 to 8 pieces and at most five on a side, found no violation, and states the outcome for 9 and 10 pieces as an assumption. The size of the game tree gives a hint why our search was so much smaller than that for checkers. Van Horssen (*21*) obtained lower bounds of $6.32^{49} \approx 1.7 \times 10^{39}$ for the game tree of checkers and $6.13^{43} \approx 7.3 \times 10^{33}$ for draughts on the same board with Brazilian rules, a ratio of about 240,000. An ideal alpha-beta search visits about the square root of the tree, which gives a ratio of about 490. This is only a hint, because all these numbers are rough. The giveaway form of Russian draughts, in which a player wins by losing all pieces, was reported in 2008 to be a win for White (*22*); that is a different game.

**Table S8. Four solutions.**

| | Checkers, 2007 | Italian draughts, 2026 | Russian draughts (this work) | Brazilian draughts (this work) |
| --- | --- | --- | --- | --- |
| Endgame tables | $3.9 \times 10^{13}$ positions, up to 10 pieces | up to 10 pieces, computed by E. Gilbert | $6.1 \times 10^{11}$ positions, up to 9 pieces | $6.4 \times 10^{11}$ positions, up to 9 pieces |
| Endgame tables checked | 8 pieces recomputed by two groups; about 25% of all results confirmed | passed the same test up to 8 pieces; assumed for 9 and 10, with a sample of 400 positions | every entry the proof can use | every entry the proof can use |
| Search | about $10^{14}$ positions | not stated | $1.6 \times 10^{11}$ positions | $2.1 \times 10^{11}$ positions |
| Computers | 50 on average in the last year | nodes of a shared cluster | one laptop | one laptop and one desktop computer |
| Evidence kept | top of the tree, about $10^{7}$ positions | all claims, 404 gigabytes | all claims needed, 16 gigabytes | all claims needed, 14 gigabytes |
| Search program must be trusted | yes | no | no | no |
| Programs that check the evidence | none; the authors repeated their own computation | two, sharing the endgame table reader | four, sharing no code, one of them proven sound in Lean | three, one of them proven sound in Lean |

The numbers of positions searched were counted in different ways and can be compared only roughly.

## S7. How to repeat the check

This section describes the record for Russian draughts. The program in Lean and the logs still use the older word “checker” for a verifier. The record for Brazilian draughts (*23*) has the same layout, with the 430 endgame table files (10.5 gigabytes) and the certificates (4.2 gigabytes packed, 13.7 unpacked). Its small check uses statement 2. Its whole check took 4 hours and 40 minutes. It also holds the verifier in Lean for the Brazilian rules with the log of its run, which took 25 hours and 12 minutes on the same computer as for Russian draughts.

Table S9 lists what the record holds (*24*). The scripts need a computer with Linux and an x86-64 processor of 2015 or later, a C++ compiler (g++), OpenSSL, zstd, Python 3, and Rust 1.82 or later. The file README.md lists the commands to install them. The build uses no network.

1. *The small check*, 5 to 30 minutes, depending on the computer. Download the package, the endgame tables, and `fatal.tar.zst` (12.8 gigabytes), and run `./check-small.sh`. The script compares all files with their SHA-256 checksums and builds the two verifiers of sections 6 and 7 and a third one, which was written from this supplement alone. All three then check a smaller certificate, which shows that White cannot win after 1.c3-d4 f6-e5 2.d4:f6 g7:e5 3.a3-b4 e5-d4 (section S5; 89,279,248 claims). The script also leaves out a file of this certificate and confirms that the first verifier refuses the rest. Finally, it tests every entry of the endgame tables with 2 to 6 pieces (section 7). It does not check the three statements themselves.

2. *The whole check*, a little more than 4 hours on four to eight threads. Download the three certificates as well and run `./check-all.sh`. All three verifiers go through each certificate, and the scan covers all 398 classes of the endgame tables. A program confirms that the three statements cover White’s seven first moves.

Each script compares its counts and checksums with those of our own runs. It ends with PASSED, REFUSED, DIFFERENT NUMBERS, or STOPPED, and a list of what was checked.

The package also holds the verifier in Lean (section 8) with the log of its run. It is started separately and needs about 22 gigabytes of memory. Table S10 gives the times.

For more certainty, write your own verifier. Sections 1 to 5 describe the rules, the numbering of squares and positions, the endgame table files, the function $T$, the certificates, and the conditions to be tested.

**Table S9. The files of the record.**

| File | Content | Gigabytes |
| --- | --- | ---: |
| `russian-draughts-draw.tar.zst` | the verifiers, scripts, README, lists of checksums, our results | 0.001 |
| `tables-2-7.tar`, `tables-8.tar`, `tables-9.tar` | the 414 endgame table files | 12.5 |
| `fatal.tar.zst` | certificate for the line 1.c3-d4 f6-e5 2.d4:f6 g7:e5 3.a3-b4 e5-d4 | 0.3 |
| `statement1.tar.zst` to `statement3.tar.zst` | the three certificates | 5.0 (16.2 unpacked) |

## S8. How the programs were written

All programs were written by AI systems between October and December 2026 under the direction of Victor N., who set the goals, chose between proposals, and provided the computers. Vasily N. chose the openings to be examined, provided a large collection of recorded games and the table of openings in machine-readable form, and tested the endgame tables and the player. He has been a Master of Sport of the Republic of Belarus in draughts since 1996 and is the author, together with I. Parchuk, of two books on openings in Russian draughts (*Debyutnaya entsiklopediya letayushchikh shashek* and *Debyutnaya entsiklopediya russkikh shashek s zherebyovkoy nachalnykh khodov i standartnymi pozitsiyami*).

- Claude Opus 5.5 (Anthropic) wrote the search, the first verifier, the neural network, the program for the bounds, and most of the program that computed the complete endgame tables. GPT-6.1 Sol and GPT-6.2 Sol (OpenAI) contributed to the last of these.
- GPT-6.3 Astra (OpenAI) wrote the second verifier. Claude Opus 5.6 (Anthropic) wrote its faster version for the scan of the endgame tables, and the third verifier. GPT-6.3 Astra also reviewed the description of the method and tried to make the first verifier accept a false claim. It succeeded by starting the verifier with zero threads, so that nothing was checked. This was repaired before any of the three statements was checked.
- Gemini 4 Neon (Google) reviewed the description of the method.
- Claude Opus 5.5 and Claude Opus 5.6 (Anthropic) wrote the player, and Claude Opus 5.6 drafted the manuscript. Claude Opus 5.6 also wrote the formal rules, the proofs, and the verifier in Lean, from this supplement and notes on the other verifiers, without opening their source code. It also adapted the programs to Brazilian draughts and wrote the new ones for it.

## S9. Computers and times

Table S10 gives the times. Three ordinary computers did the work, apart from the complete endgame tables for Russian draughts, which were computed on a rented one.

- *Laptop:* MacBook Pro (16-inch, 2019), Intel Core i9-9980HK, 8 cores, 64 gigabytes of memory.
- *Desktop:* Intel Core i9-11900K, 8 cores, 92 gigabytes of memory, NVIDIA RTX 3080 Ti with 12 gigabytes.
- *Server:* AMD Ryzen 5 3600, 6 cores, 64 gigabytes of memory.
- *Rented computer:* 30 processor cores, 257 gigabytes of memory, NVIDIA RTX 3090.

**Table S10. How long each step took.** Most runs shared the computer with other work, so the times are upper limits rather than measurements of speed. The bounds for Russian draughts were computed with an early program that used only the processor, those for Brazilian draughts with a later one that used the graphics card.

| Step | Russian draughts | Brazilian draughts |
| --- | --- | --- |
| Complete endgame tables, 2 to 8 pieces | 1 hour, rented computer | 37 minutes, desktop |
| Bounds for 9 pieces | 6 hours, server (4 threads) | 78 minutes, desktop |
| Search for the proof | 14.3 hours, laptop (12 threads); 164 thread hours | 10.5 hours, laptop and desktop together; 225 thread hours |
| Checking the certificates | 29 minutes (verifier 1), 34 minutes (verifier 2, 1 thread), 8 minutes (verifier 3), desktop | 13 minutes (verifier 1), 47 minutes (verifier 2, 1 thread), desktop |
| Testing all endgame tables | 2 hours 33 minutes, desktop (16 threads) | 3 hours 43 minutes, desktop (8 to 10 threads) |
| Endgame tables and certificates with the verifier in Lean | 18 hours 24 minutes, server (12 threads), 22 gigabytes of memory | 25 hours 12 minutes, server (12 threads), 19 gigabytes of memory |